\documentclass[11pt]{article}
\usepackage{acl}

\usepackage{times}
\usepackage{latexsym}
\usepackage{multirow}
\usepackage{amsmath}
\usepackage{graphicx}
\usepackage{xcolor,colortbl}
\usepackage{url}
\begin{document}

\title{Joint Argument Identification and Causal Relation Classification for Discourse Causality Extraction}

\author{
Ken Yano\thanks{This paper was written while the author was at Tokyo Institute of Technology (now Institute of Science Tokyo).} \\
National Institute of Advanced Industrial Science \\
and Technology (AIST) \\
\texttt{yano.ken@aist.go.jp}
\And
Manabu Okumura \\
Institute of Science Tokyo \\
\texttt{oku@pi.titech.ac.jp}
}

\date{}

\maketitle

\begin{abstract}
Causality extraction from natural language text is an important task for various NLP applications, including question answering, information retrieval, and summarization. Previous methods have often relied on manually constructed linguistic and syntactic rules, frequently tailored to domain-specific datasets. With the increasing availability of large datasets and computational resources, however, approaches that do not rely on manually engineered features or rules have become increasingly popular.
In this study, we use the PDTB-3.0 corpus, originally developed for discourse analysis, to investigate causality extraction by focusing exclusively on the corpus's annotated causal relations.
We define causality extraction as the task of identifying a connective, when present, and its corresponding argument pair in the input, and determining whether the arguments are causally related. The arguments may occur within a single sentence or across two adjacent sentences.
We propose and evaluate two models based on transfer learning from BERT: (1) a two-step pipeline model and (2) a multi-task model. Our results show that the multi-task model outperforms the two-step model and performs on par with or better than previously proposed state-of-the-art models.
\end{abstract}

\section{Introduction}
Extracting causal relations from natural language text has attracted much attention because this information is important for applications in question answering, text summarization, and knowledge extraction through text mining.

Causal relations can be expressed explicitly with clue phrases, such as causal connectives or verbs. However, there are many cases in which they are expressed implicitly, without such clue words. In addition, they may occur within a sentence (intra-sentence) or across sentences (inter-sentence). Hence, automatically extracting causal relations from text remains a challenging task in the NLP community.

Meanwhile, in the current NLP paradigm, transfer learning has become a common approach. It utilizes large-scale language models trained on large amounts of text to solve downstream tasks with relatively small amounts of supervised data, and it has been shown to improve performance dramatically.
Following this approach, we use the pretrained Bidirectional Encoder Representations from Transformers (BERT) model to extract causal relations expressed explicitly or implicitly in text \cite{Devlin2018}.

To prepare the dataset for our task, we used the Penn Discourse Treebank 3.0 (PDTB-3.0) \cite{Prasad2018}, which was developed for discourse analysis. We focused exclusively on causal discourse relations. Given the annotation scheme of PDTB-3.0, our causality extraction task consists of two subtasks: (1) identifying the connective, if present, and the corresponding argument pair, and (2) determining whether the arguments are causally related.

To this end, we first propose a two-step method that solves the two subtasks sequentially, following the pipeline-based PDTB parsing architecture \cite{Lin2010}.
Second, we propose a multi-task model that solves the two subtasks jointly. This model avoids making hard decisions early, allowing information from the two tasks to be shared. Our experimental results show that this model is particularly effective for implicit cases. Moreover, comparisons with previous methods show that our multi-task model performs on par with or better than those methods. Unlike previous PDTB parsing methods, our models do not distinguish among relation types such as Explicit and Implicit when defining the target task. This consolidation simplifies the task without adversely affecting performance.

\section{Related Work}
\label{sec:related_works}
\citet{Kyriakakis2019} proposed a method to detect sentences conveying causal relations without extracting the participating causal entities. The model used a bidirectional gated recurrent unit (GRU) with self-attention and pretrained word2vec embeddings. They used several corpora of varying sizes, such as SemEval-2010, Causal-TimeBank, and BioCausal. They compared the performance of the model against similar models by replacing the word2vec embeddings with either ELMo \cite{peters-etal-2018-deep} or BERT \cite{Devlin2018}. They reported that transfer learning with ELMo and BERT improved model performance when only a small number of training samples was available. However, when larger amounts of training data were used, they found no significant differences from the base model.

\citet{Dasgupta2018} proposed a bidirectional long short-term memory (Bi-LSTM) model with linguistic information to automatically extract cause-effect relations from text. They manually annotated a dataset of 8,000 sentences by tagging the role of each word as ``cause,'' ``effect,'' ``causal connectives,'' or ``None.'' They used two types of word embeddings as the input to the Bi-LSTM \cite{Hochreiter1997}: pretrained GloVe word vectors \cite{Pennington2014} and representations of linguistic features, such as part of speech (POS) \cite{Manning2014}, universal dependency relations \cite{De-marneffe2006}, and positional information in syntactic phrase structures. They also used semantic features identified by \citet{Girju2003}. They compared the model against two baselines, a rule-based model and a conditional random field (CRF)-based model \cite{Lafferty2001}, and claimed that the linguistically informed Bi-LSTM outperformed the baselines.

PDTB discourse parsing has been studied extensively. \citet{Lin2010} proposed a pipeline algorithm that mimics the annotation procedure by sequentially performing the following tasks: 1) identifying discourse connectives, 2) labeling their Arg1 and Arg2 spans, and 3) recognizing their relation types. To identify and extract arguments, they used the sentence parse tree along with other linguistic features. \citet{Biran2015} proposed the two-tagger approach, which reformulates discourse parsing as two simpler tagging tasks: identifying the relation within each sentence and identifying the relation between each adjacent pair of sentences.

The CoNLL-2015 and CoNLL-2016 shared tasks dealt with PDTB shallow discourse parsing \cite{xue-etal-2015-conll, xue-etal-2016-conll}.
Because implementing and evaluating a full PDTB parser is complex, the CoNLL-2016 shared task also included a supplementary task: classifying discourse senses given gold-standard argument pairs.
Consequently, several prior studies specifically aim to improve the classification performance of implicit discourse relations given gold-standard argument pairs \cite{liu-li-2016-recognizing, wang-lan-2016-two, liu-yang-2016-implicit, guo-etal-2018-implicit}.

\section{Adaptation of the PDTB-3.0 Corpus}
\label{sec:pdtb}
We used PDTB-3.0 \cite{PDTB-3} for our causal relation extraction task. PDTB is a corpus in which the Wall Street Journal (WSJ) corpus is annotated with low-level discourse structure within and between phrases and sentences. PDTB-3.0 improves on its predecessor, PDTB-2.0 \cite{Prasad2018}, in both the quantity and quality of its annotations.

The PDTB distinguishes between Explicit and Implicit discourse connectives. Explicit connectives are drawn primarily from well-defined syntactic classes. Implicit connectives are inserted between adjacent sentences within a paragraph when the sentences are not explicitly linked by a connective from one of these syntactic classes.

Adjacent sentence pairs between which annotators found no Implicit connective to be appropriate are further distinguished as (a) AltLex, where a discourse relation is inferred, but the insertion of an Implicit connective leads to redundancy in its expression because the relation is alternatively lexicalized by some other expression; (b) EntRel, where no discourse relation can be inferred and where the second sentence only serves to provide some further description of an entity in the first sentence; and (c) NoRel, where neither a discourse relation nor entity-based coherence can be inferred between the adjacent sentences \cite{Prasad2018}.
In PDTB-3.0, two new relation types, Hypophora and AltLexC, are introduced. Hypophora specifies the relation for Question-Answer pairs, and AltLexC is used to record where, within a sentence, a lexico-syntactic construction has been recognized as signaling a discourse relation \cite{PDTB-3}.

Discourse-related labels (called \textit{senses} in the PDTB) are defined in a three-level hierarchical structure. At the highest level (Level 1), four classes are defined: Temporal, Contingency, Comparison, and Expansion. More detailed labels are defined in Levels 2 and 3.

In this study, we constructed the dataset so that instances whose discourse sense is the Level-2 sense Contingency.Cause, which defines causal relationships, we label positive (Pos), and label all others negative (Neg).

A few examples of Contingency.Cause instances in the corpus are shown below.

\begin{itemize}
\small
\item Runways at San Francisco weren't damaged, \textit{but traffic was being limited yesterday to 27 arrivals and 27 departures an hour---down from 33 to 45 an hour normally}---\underline{mainly because} \textbf{the noise level in the control tower was overwhelming without the windows}, a Federal Aviation Administration (FAA) spokeswoman said. [wsj 1803]
\item \textit{But service on the line is expected to resume by noon today}. \\ \underline{(Implicit=since)} ``\textbf{We had no serious damage on the railroad},'' said a Southern Pacific spokesman. [wsj 1803]
\item \textit{Now, though, enormous costs for earthquake relief will pile on top of outstanding costs for hurricane relief}. ``\underline{That obviously means} that \textbf{we won't have enough for all of the emergencies that are now facing us}, and we will have to consider appropriate requests for follow-on funding,'' Mr. Fitzwater said. [wsj 1824]
\end{itemize}

Examples shown in italics, bold, and underline indicate ARG1, ARG2, and CONN (discourse connective), respectively. The first two examples are labeled as Contingency.Cause.Reason, where ARG2 is the reason, explanation, and basis, and ARG1 is the result. The first is an explicit case with CONN present, and the second is an implicit case with no CONN. The last example is Contingency.Cause.Result, where ARG1 is the reason, explanation, and basis, and ARG2 is the result.
In the PDTB, the argument syntactically bound to CONN is ARG2, and the other is ARG1.

\begin{figure*}[tbh]
\centering
\includegraphics[width=1.0\linewidth]{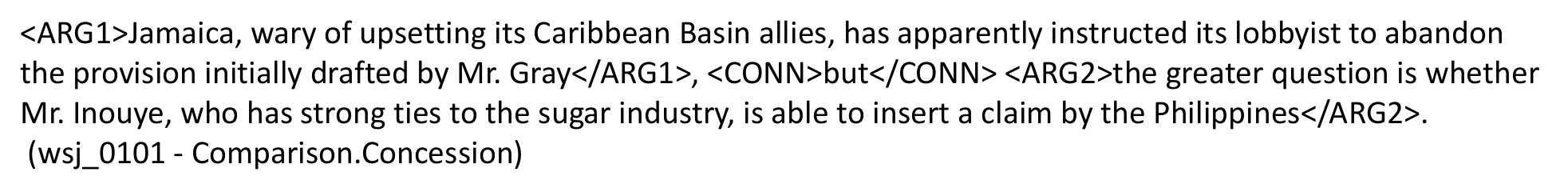}
\caption{A sample sentence annotated with CONN, ARG1, and ARG2 in XML format. Because the original discourse label is Comparison.Concession, the causality label of this sample is negative.}
\label{fig:input_form}
\end{figure*}

We represent the text span of each label using seven IOB2 tags: \texttt{B-ARG1}, \texttt{I-ARG1}, \texttt{B-ARG2}, \texttt{I-ARG2}, \texttt{B-CONN}, \texttt{I-CONN}, and \texttt{O}. Figure~\ref{fig:input_form} shows an example sentence annotated with ARG1, ARG2, and CONN in XML format.

\section{Proposed Methods}
Our target task consists of two objectives: 1) identifying the discourse argument pair and the connective, if it exists, and 2) classifying the causality between the arguments. To address this task, we propose two models: a two-step model that solves these subtasks sequentially and a multi-task model.

Because the text spans of CONN, ARG1, and ARG2 provide important clues for causality classification, one natural approach is to identify these spans first and then perform classification using the predicted labels.
Thus, the two-step model recognizes the positions and spans of the two arguments, ARG1 and ARG2, and the connective, CONN, in the input sentence(s). Then, using the estimated label spans and the input sentences, it classifies whether the arguments are causally related.

\begin{figure*}[tbh]
\begin{minipage}[t]{0.48\textwidth}
\centering
\includegraphics[width=0.9\linewidth]{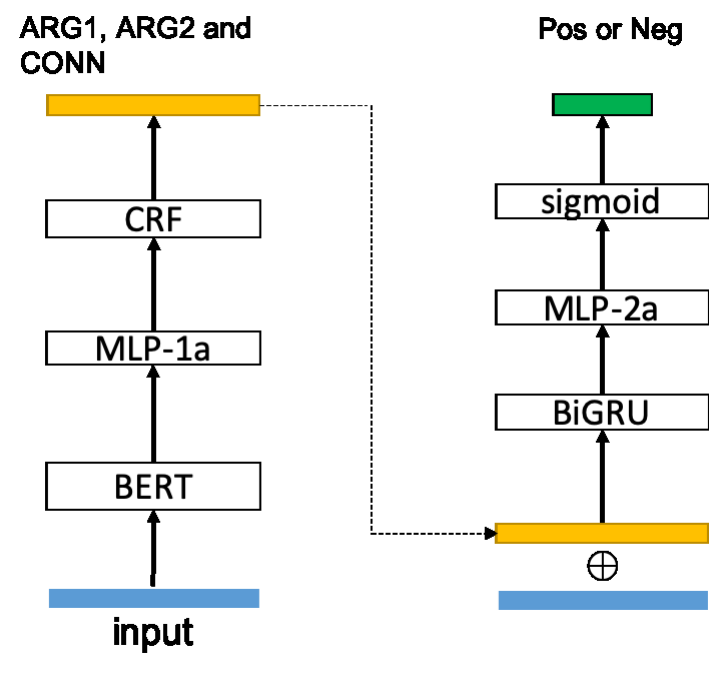}
\par\smallskip\textbf{(a) 2step\_BERT-CRF-GRU}
\end{minipage}
\begin{minipage}[t]{0.48\textwidth}
\centering
\includegraphics[width=0.9\linewidth]{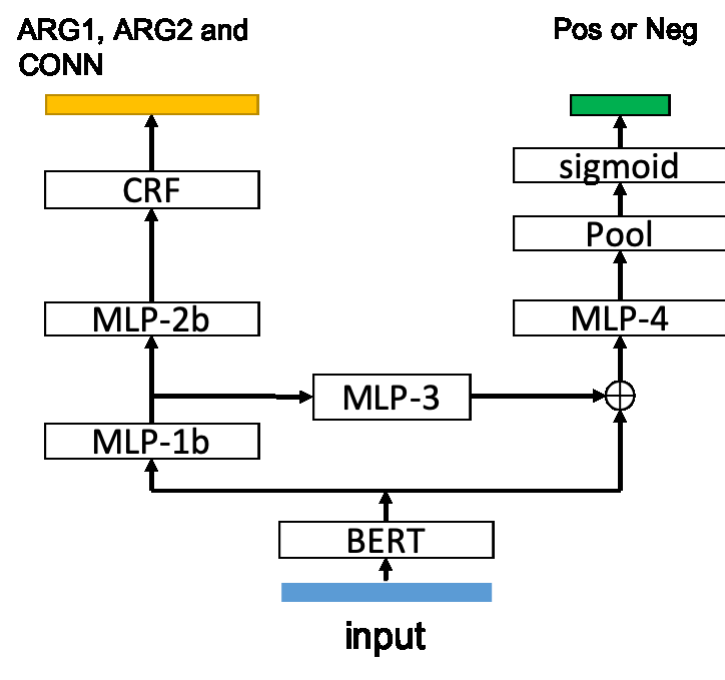}
\par\smallskip\textbf{(b) MT\_BERT-CRF}
\end{minipage}
\caption{(a) Two-step model. The left network determines the label spans for ARG1, ARG2, and CONN using BERT and a CRF. The right network, which contains a BiGRU, classifies the causality from the input and the label spans estimated by the left network. (b) Multi-task model. The model jointly determines the label spans for ARG1, ARG2, and CONN and classifies causality based on BERT's output.}
\label{fig:model}
\end{figure*}

In contrast, the multi-task model performs the two tasks jointly. Text span identification and causality classification are related: information useful for one task may also provide useful clues for the other. Accordingly, the model jointly predicts the ARG1 and ARG2 spans, the CONN span, and the causal relation.
Fig.~\ref{fig:model} shows details of both models.

The input consists of either one sentence or two consecutive sentences. It is converted into the format required by BERT by inserting the special token \texttt{[CLS]} at the beginning and the special token \texttt{[SEP]} at the end of each sentence.

For two adjacent sentences, let $s^1=\{w^1_1,w^1_2,\dots,w^1_{n_1}\}$ and $s^2=\{w^2_1,w^2_2,\dots,w^2_{n_2}\}$ be the inputs; the input sequence $s$ is then represented as in Eq.~\ref{eqn:bert_input}.

\begin{equation}
s = \{\texttt{[CLS]}, w^1_{1:n_1}, \texttt{[SEP]}, w^2_{1:n_2}, \texttt{[SEP]}\}
\label{eqn:bert_input}
\end{equation}

First, the BERT tokenizer converts each input word into one or more subword tokens. We assign each token a token type ID indicating the sentence to which it belongs, as well as a position ID indicating its position in the input sequence. We also convert the original word-level IOB2 labels into the corresponding subword-level format.

We used the pretrained BERT model (bert-base-cased), which contains 12 layers.
BERT has an output dimension of 768 and a vocabulary size of 28,996.
Note that our proposed models ignore the zeroth output from BERT corresponding to the ``[CLS]'' token.
Below, we describe each model in detail.

\subsection{Two-step Model}
The network of the two-step model is shown in Fig.~\ref{fig:model}(a) and is denoted by 2step\_BERT-CRF-GRU.
The left network estimates the label spans using BERT and a CRF. The right network classifies causality from the input concatenated with the label spans estimated by the left network.

Each multilayer perceptron (MLP) is specified as a sequence of tuples $(d_{\mathrm{in}}, d_{\mathrm{out}}, f)$, each denoting a linear layer with input dimension $d_{\mathrm{in}}$ and output dimension $d_{\mathrm{out}}$, followed by the activation function $f$ (omitted if there is none).
MLP-1a has two hidden layers, $(768, 200, \mathrm{ReLU})$ and $(200, 100, \mathrm{ReLU})$, and an output layer, $(100, 7)$, which produces the scores for the seven IOB2 labels.

The BiGRU in the right network is a one-layer bidirectional GRU.
The BiGRU takes the concatenation of the token embeddings and label embeddings as input. The token and label embeddings have dimensions 100 and 10, respectively, and the BiGRU hidden size is 100.

MLP-2a has two hidden layers, $(200, 100, \mathrm{ReLU})$ and $(100, 30, \mathrm{ReLU})$, and an output layer, $(30, 1)$, which produces the causality score.
The input to MLP-2a is the concatenation of the last hidden states of the forward and backward GRUs.

The loss of the left network, denoted by $L_{CRF}$, is the negative log-likelihood of the CRF for the true IOB sequences, and that of the right network, denoted by $L_{Causality}$, is defined as the binary cross-entropy between the true and estimated class labels. We trained the two networks separately. When training the right network, we used the true IOB label sequences.

\subsection{Multi-task Model}
The network of the multi-task model is shown in Fig.~\ref{fig:model}(b) and is denoted by MT\_BERT-CRF.
In this model, the output from BERT is shared by two sub-networks that are loosely coupled through an MLP layer. The left sub-network determines the label spans for ARG1, ARG2, and CONN, and the right sub-network classifies the causality.

MLP-1b has two hidden layers, $(768, 200, \mathrm{ReLU})$ and $(200, 100, \mathrm{ReLU})$, and is followed by MLP-2b, a single output layer $(100, 7)$ that produces the scores for the seven IOB2 labels. MLP-3 is a single linear layer $(100, 100)$ without an activation function that transforms features useful for the left sub-network into features for the right sub-network.

The output of MLP-3 is concatenated with the output from BERT and then fed to MLP-4, which has two hidden layers, $(868, 100, \mathrm{ReLU})$ and $(100, 50, \mathrm{ReLU})$, and an output layer, $(50, 1)$. The input dimension, 868, is the sum of the BERT output dimension (768) and the MLP-3 output dimension (100).

The pooling layer in the right subnetwork performs average pooling.
The combined network loss, $L_{CRF} + L_{Causality}$, of the left and right sub-networks is defined in the same way as in 2step\_BERT-CRF-GRU.

To evaluate the effect of pretrained BERT, we define another multi-task model, denoted as MT\_GRU-CRF, by replacing BERT in MT\_BERT-CRF with a bidirectional GRU on top of a token embedding layer.
The dimension of the embedding layer is set to 100.
For MT\_GRU-CRF, we used max pooling instead of mean pooling because it performed better in preliminary experiments.

\subsection{Training}
We freeze the BERT parameters when training the proposed models because preliminary experiments showed that this setting performed better than fine-tuning BERT together with the remaining network parameters.
We set the mini-batch size to 16 and the number of epochs to 50 for all models.
We set the initial learning rate to 0.005 with a reduction rate of 0.5. We used the Adam optimizer \cite{Kingma2015Adam}. We evaluated the trained model that performed best on the validation dataset.

\section{Results}
\label{sec:results}
PDTB-3.0 contains 25 sections, numbered from 0 to 24. We use section 0 for validation, section 24 for testing, and sections 1--23 for training.

Table~\ref{tbl:dataset} shows the number of samples for the Pos and Neg classes in the training, validation, and test datasets, broken down by relation type between ARG1 and ARG2. Note that the dataset is imbalanced: the number of Neg samples is about five times that of Pos samples in the training set and about 2.6 and 2.9 times in the validation and test sets, respectively.

\begin{table*}[tb]
\small
\setlength\tabcolsep{5.0pt}
\centering
\begin{tabular}{l|c|l|l|l|l|l|l|l}
\multirow{2}{*}{Dataset} & \multirow{2}{*}{Causal Label} & \multirow{2}{*}{Samples} & \multicolumn{6}{l}{Relation types between ARG1 and ARG2} \\ \cline{4-9}
& & & Explicit & Implicit & AltLex & AltLexC & EntRel & Hypophora \\ \hline \hline
Training & Pos & 8368 & 2127 & 5360 & 854 & 27 & - & - \\
& Neg & 40763 & 19907 & 14917 & 575 & 96 & 5141 & 127 \\ \hline
Validation & Pos & 654 & 327 & 97 & 199 & 31 & - & - \\
& Neg & 1727 & 834 & 634 & 19 & 6 & 230 & 4 \\ \hline
Test & Pos & 276 & 73 & 182 & 20 & 1 & - & - \\
& Neg & 789 & 163 & 419 & 25 & 10 & 163 & 9
\end{tabular}
\caption{Number of samples per causal label in the training, validation, and test datasets, broken down by relation type between ARG1 and ARG2.}
\label{tbl:dataset}
\end{table*}

Table~\ref{tbl:chunking} shows label span identification performance for ARG1, ARG2, and CONN for the proposed models and the CRF \cite{Lafferty2001} baseline. Performance was measured using the NER evaluation method \cite{tjong-kim-sang2000}.
For the CRF baseline, we used the linguistic features from \cite{Ghosh2011a}, including word, POS, lemma, main verb, and IOB-Chain. The IOB-Chain is the path in the syntactic tree from the root node to the current token, prefixed with information on whether the token is at the beginning (B-) or inside (I-) of the constituent. We used CRF++\footnote{\url{https://taku910.github.io/crfpp/}} to implement the baseline.

Grey shading indicates the highest F1 scores for CONN, ARG1, and ARG2.
For all models, the F1 scores of CONN are much higher than those of ARG1 and ARG2. When comparing the two arguments, ARG1's F1 scores are much lower than ARG2's, reflecting greater ambiguity in ARG1's position and span than in ARG2's.

For each model, we ran a permutation test on the F1 scores of CONN, ARG1, and ARG2 against the CRF baseline. The symbols \texttt{*} and \texttt{**} following an F1 score in Table~\ref{tbl:chunking} indicate statistically significant differences at $p < 0.05$ and $p < 0.01$, respectively.

The slightly higher performance of MT\_BERT-CRF over 2step\_BERT-CRF-GRU suggests that label span identification partly benefits from causal classification. Intuitively, this explains the multi-task model's effectiveness for our target task.

The lower scores of MT\_GRU-CRF compared with MT\_BERT-CRF indicate the strength of BERT's multi-layer, multi-head attention mechanism in capturing the complex interactions between discourse-related argument pairs.

Table~\ref{tbl:classification} shows the causal classification performance of the two multi-task models (MT\_BERT-CRF and MT\_GRU-CRF) and the two-step model (2step\_BERT-CRF-GRU). Performance was measured in accuracy, precision, recall, and F1. Except for accuracy, MT\_BERT-CRF achieved the best scores. The combination of the lowest F1 score and the highest accuracy for 2step\_BERT-CRF-GRU suggests that the pipeline approach is vulnerable to error propagation, which may reduce its classification performance.
The last row shows the oracle scores for 2step\_BERT-CRF-GRU when using the gold CONN, ARG1, and ARG2. Note that MT\_BERT-CRF still outperforms the oracle F1 score of 2step\_BERT-CRF-GRU.

To confirm the results, we performed permutation tests on the absolute differences in F1 scores among the three models. The results indicate that the F1 score of MT\_BERT-CRF is significantly higher than those of MT\_GRU-CRF ($p < 0.01$) and 2step\_BERT-CRF-GRU ($p < 0.01$). Moreover, the F1 score of MT\_GRU-CRF is significantly higher than that of 2step\_BERT-CRF-GRU ($p < 0.05$). These results support the superiority of the multi-task model over the two-step model. The higher performance of MT\_BERT-CRF compared with MT\_GRU-CRF indicates that pretrained BERT is better at capturing the interactions among argument pairs than the task-specific GRU model.

\begin{table*}[tb]
\centering
\small
\begin{tabular}{l|lll|lll|lll|lll}
& \multicolumn{3}{l}{MT\_BERT-CRF} & \multicolumn{3}{l}{MT\_GRU-CRF} & \multicolumn{3}{l}{2step\_BERT-CRF-GRU} & \multicolumn{3}{l}{CRF (baseline)} \\
& P & R & F1 & P & R & F1 & P & R & F1 & P & R & F1 \\ \hline \hline
CONN & 63.9 & 74.1 & \cellcolor[rgb]{0.9, 0.9, 0.9}68.6** & 62.4 & 70.0 & 66.0 & 63.2 & 72.9 & 67.7** & 59.5 & 64.6 & 61.9 \\
ARG1 & 59.5 & 58.0 & 58.7** & 54.4 & 51.1 & 52.7** & 60.8 & 58.9 & \cellcolor[rgb]{0.9, 0.9, 0.9}59.9** & 47.0 & 43.3 & 45.1 \\
ARG2 & 63.5 & 63.8 & \cellcolor[rgb]{0.9, 0.9, 0.9}63.7** & 61.0* & 59.3 & 60.1* & 62.8 & 63.1 & 63.0** & 53.7 & 53.3 & 53.5
\end{tabular}
\caption{Precision (P), recall (R), and F1 scores for label span identification of ARG1, ARG2, and CONN across the three proposed models and the CRF baseline. Scores with shading indicate the highest F1 score for each label type. The symbols \texttt{*} and \texttt{**} following an F1 score indicate hypothesis-test results against the CRF baseline, with $p < 0.05$ and $p < 0.01$, respectively.}
\label{tbl:chunking}
\end{table*}

\begin{table*}[tb]
\small
\centering
\begin{tabular}{l|l|l|l|l}
                & Accuracy & Precision & Recall & F1    \\ \hline \hline
MT\_BERT-CRF    & 75.22    & \cellcolor[rgb]{0.9, 0.9, 0.9}38.93     & \cellcolor[rgb]{0.9, 0.9, 0.9}71.38  & \cellcolor[rgb]{0.9, 0.9, 0.9}50.38 \\
MT\_GRU-CRF     & 74.97    & 35.85     & 53.26  & 42.86 \\
2step\_BERT-CRF-GRU & \cellcolor[rgb]{0.9, 0.9, 0.9}76.95    & 35.49     & 37.68  & 36.56 \\ \hline
2step\_BERT-CRF-GRU (oracle) & 80.46    & 44.76     & 46.38  & 45.55
\end{tabular}
\caption{Causal classification performance of MT\_BERT-CRF, MT\_GRU-CRF, and 2step\_BERT-CRF-GRU. Scores with shading indicate the highest score in each column. The last row shows the oracle scores for 2step\_BERT-CRF-GRU when using the gold CONN, ARG1, and ARG2.}
\label{tbl:classification}
\end{table*}

\subsection{Comparative Analysis}
We compared the performance of our models with that of several previous models related to our task. Specifically, we evaluated the following four models. We implemented all of them following the original papers and used the reported parameter values.

To train and evaluate the models, we used the same PDTB-3.0-based dataset described in Section~\ref{sec:pdtb}. Because each model's task setting differs slightly from ours, we adjusted the input formats to match their assumptions. Below, we briefly describe the experimental settings for each model.

\begin{itemize}
\item BERT+BiGRUATT \cite{Kyriakakis2019}: It uses transfer learning with BERT and classifies causality from the input sentence(s) without identifying argument pairs or the connective.
\item CNN \cite{wang-lan-2016-two}: It classifies causality from the gold argument pairs without connective information. In the original full PDTB parser, a convolutional neural network (CNN) is used for non-explicit sense classification. For word embeddings, the model uses 300-dimensional Google word2vec embeddings \cite{Mikolov2013}, which are fixed during model training.
\item MMNA \cite{liu-li-2016-recognizing}: It classifies causality from the gold argument pairs without connective information.
The model uses 50-dimensional pretrained word embeddings from GloVe \cite{Pennington2014}, which are updated during model training.
\item TIASL \cite{guo-etal-2018-implicit}: It classifies causality from the gold argument pairs without connective information.
The model uses 50-dimensional pretrained GloVe word embeddings, which are fixed during model training.
\end{itemize}

Note that for CNN, MMNA, and TIASL, we did not use the gold text span for CONN in the case of Explicit or AltLex/AltLexC because these models are intended for the Implicit case only.

\begin{table*}[tbh]
\small
\centering
\begin{tabular}{l|llll|llll|llll}
                & \multicolumn{4}{l}{Explicit} & \multicolumn{4}{l}{AltLex/AltLexC} & \multicolumn{4}{l}{Implicit} \\
                & ACC   & P     & R     & F1   & ACC     & P      & R      & F1     & ACC   & P     & R     & F1   \\ \hline \hline
MT\_BERT-CRF    & 82.1  & 33.1  & 78.1  & 46.5 & \cellcolor[rgb]{0.9, 0.9, 0.9}73.2    & 59.4   & \cellcolor[rgb]{0.9, 0.9, 0.9}90.5   & \cellcolor[rgb]{0.9, 0.9, 0.9}71.7   & 68.9  & 49.0  & 66.5  & 56.4 \\
MT\_GRU-CRF     & \cellcolor[rgb]{0.9, 0.9, 0.9}85.9  & \cellcolor[rgb]{0.9, 0.9, 0.9}37.7  & 63.0  & \cellcolor[rgb]{0.9, 0.9, 0.9}47.2 & 69.6    & \cellcolor[rgb]{0.9, 0.9, 0.9}60.0   & 57.1   & 58.5   & 63.7  & 41.6  & 48.9  & 44.9 \\
2step\_BERT-CRF-GRU & \cellcolor[rgb]{0.9, 0.9, 0.9}85.9  & 37.5  & 61.6  & 46.6 & 55.4    & 40.9   & 42.9   & 41.9   & 65.7  & 40.3  & 27.5  & 32.7 \\  \hline
BERT+BiGRUATT       & 80.3  & 31.8  & \cellcolor[rgb]{0.9, 0.9, 0.9}84.9  & 46.3 & 69.6    & 56.7   & 81.0   & 66.7   & \cellcolor[rgb]{0.9, 0.9, 0.9}69.9  & \cellcolor[rgb]{0.9, 0.9, 0.9}50.2  & \cellcolor[rgb]{0.9, 0.9, 0.9}68.7  & \cellcolor[rgb]{0.9, 0.9, 0.9}58.0 \\
CNN             & 76.6  & 18.6  & 39.7  & 25.3 & 60.7    & 47.1   & 38.1   & 42.1   & 66.1  & 42.5  & 34.1  & 37.8 \\
MMNA            & 70.0  & 17.1  & 52.1  & 25.8 & 53.6    & 40.0   & 47.6   & 43.5   & 64.2  & 42.1  & 48.4  & 45.0 \\
TIASL           & 66.8  & 14.3  & 46.6  & 21.9 & 62.5    & 50.0   & 61.9   & 55.3   & 66.2  & 45.4  & 57.1  & 50.6
\end{tabular}
\caption{Comparison of causal classification performance between our models (first three rows) and the four other models. Performance was measured in accuracy (ACC), precision (P), recall (R), and F1. To ensure a fair comparison despite different input formats and testing environments, we measured performance separately for each relation type between the argument pair: Explicit, AltLex/AltLexC, and Implicit. Scores with grey shading indicate the best performance in each column.}
\label{tbl:error_kind}
\end{table*}

Table~\ref{tbl:error_kind} shows the causal classification performance of our proposed models in the first three rows, followed by the four previously proposed models.
Performance was measured in accuracy (ACC), precision (P), recall (R), and F1. To ensure fairness across different input settings, we measured performance independently for each relation type between argument pairs: Explicit, AltLex/AltLexC, and Implicit.
For each column in Table~\ref{tbl:error_kind}, we highlight the best score with a grey background.

For the Explicit case, the last three models' low performance is expected because they do not use CONN information.
Among the other models, MT\_GRU-CRF has the best F1 score; however, we found no statistically significant differences among them.
This suggests that, in the Explicit case, our multi-task and two-step models perform equivalently.

For the AltLex/AltLexC case, MT\_BERT-CRF performs best on accuracy, recall, and F1. However, we found no statistically significant differences from any other model except 2step\_BERT-CRF-GRU, with a $p$-value of $0.005$.
This is due to the small sample size of the AltLex/AltLexC test cases: only 56 samples (21 positive and 35 negative; Table~\ref{tbl:dataset}).

For the Implicit case, BERT+BiGRUATT performs best on all measures. However, the difference in F1 scores from MT\_BERT-CRF is only 1.6, and we confirmed it is not statistically significant.
MT\_BERT-CRF achieves F1 scores 18.6, 11.4, and 5.8 points higher than CNN, MMNA, and TIASL, respectively, and we confirmed significant differences between MT\_BERT-CRF and CNN ($p < 0.01$) and between MT\_BERT-CRF and MMNA ($p < 0.05$).
We also trained and evaluated the models using only the implicit dataset, and MT\_BERT-CRF's superiority over these models did not change.

Among our proposed models, we confirmed that the F1 score of MT\_BERT-CRF is significantly higher than that of MT\_GRU-CRF ($p < 0.05$) and 2step\_BERT-CRF-GRU ($p < 0.01$).
Similarly, the F1 score of MT\_GRU-CRF is significantly higher than that of 2step\_BERT-CRF-GRU ($p < 0.05$).

These results suggest that, among our proposed models, MT\_BERT-CRF's higher performance mostly came from the Implicit case, and the hypothesis tests confirmed the multi-task model's advantages over the two-step models.

The comparable performance of BERT+BiGRUATT and MT\_BERT-CRF is probably because both use BERT. However, BERT+BiGRUATT only detects whether a causal relationship exists in the input, whereas MT\_BERT-CRF also detects the connective and the argument pair and classifies whether causality exists between the arguments, making the task much more challenging.

\section{Conclusion}
To detect argument pairs and classify whether causality exists within a sentence or across two consecutive sentences, we proposed and evaluated two BERT-based transfer-learning methods.
Our proposed methods aim to work for both explicit and implicit cases: the former corresponds to cases in which a causal connective exists in the input, and the latter to cases in which no such connective exists but the causal relation can be inferred implicitly between the argument pair.

The first model is a two-step approach that divides the task into two subtasks: (1) argument-span detection and (2) causality classification. The second model is a multi-task model that solves both subtasks jointly and is designed to mitigate error propagation in the pipeline approach.

The experimental results show that the multi-task model significantly outperforms the two-step model and that the BERT-based multi-task model significantly outperforms the GRU-based multi-task model.

Comparative results showed that the BERT-based multi-task model performs on par with or outperforms previous models that were designed to analyze discourse relations, including causality, specifically for implicit cases.

Although BERT+BiGRUATT performs slightly better than MT\_BERT-CRF, it only classifies causality in the input without detecting the arguments, making the task less challenging.
Because both models are based on transfer learning from BERT, our results provide strong evidence that pretrained BERT is effective at analyzing discourse relations, including causality, between an argument pair with or without clue words such as causal connectives.

Although this study focused on causal relation extraction among PDTB discourse relations, our proposed model can easily be extended to classify other discourse relations, possibly as a general PDTB parser.

\bibliography{yanobib}

\end{document}